# Rule-based decision support for empiric antibiotic prescribing: a proof-of-concept study of explicit recommendation boundaries

**Francisco J. Gárate**[1], **Paloma Chausa**[1], **Judit López Luque**[2], **Montserrat Sanmarti Vilamala**[2], **Araceli González-Cuevas**[2], **Alba Rivera Martínez**[3], **Joaquín López-Contreras**[3], **Simona Mihaella Iftimie**[4], **Alfredo Jover-Sáenz**[5], **Enrique J. Gómez**[1], **Vicens Díaz-Brito**[2]

[1] Universidad Politécnica de Madrid, Spain
[2] Parc Sanitari Sant Joan de Déu, Spain
[3] Hospital de la Santa Creu i Sant Pau, Spain
[4] Hospital Universitari Sant Joan de Reus, Spain
[5] Hospital Universitari Arnau de Vilanova, Spain

## Abstract

Translating antibiotic prescribing guidelines into automated decision support requires defining when recommendations should be issued or withheld. This study examined explicit recommendation boundaries for computational verification of prescribing policies before clinical implementation. A rule-based system with six guideline-informed policies and five antibiotics was developed for initial empiric treatment of adults with complicated urinary tract infection, including acute pyelonephritis. Thirty-six synthetic scenarios were evaluated across four configurations: a baseline allowing non-recommendation, forced recommendation and two alternative policies addressing concurrent risk of extended-spectrum beta-lactamase (ESBL)-producing organisms and Pseudomonas infection. We assessed recommendation coverage, concordance with predefined reference regimens and adherence to prescribing restrictions. The baseline recommended antibiotics in 27/36 scenarios (75.0%) and withheld recommendations in nine: five rule gaps, two predefined policy conflicts and two scope exclusions. Concordance was 25/27 (92.6%). Forced recommendation increased coverage to 36/36, with concordance of 29/34 evaluable cases (85.3%), but produced two out-of-scope recommendations. Both alternative policies increased coverage to 29/36 (80.6%), with concordance of 26/29 (89.7%), changing only the two targeted scenarios. No configuration recommended a carbapenem without the predefined ESBL risk factor. Explicit recommendation boundaries can support reproducible computational verification of prescribing policies. These findings are limited to a fixed synthetic verification suite with reference regimens that were not independently validated. Clinical appropriateness, safety and usefulness remain to be established.

## 1. Introduction

Empirical antibiotic prescribing requires balancing the likelihood of adequate antimicrobial coverage against the potential consequences of unnecessary broad-spectrum antibiotic use. Variability in antibiotic prescribing between hospitals reflects, among other factors, differences in clinical practice and institutional prescribing policies [1]. The development and implementation of local treatment guidelines constitute important components of antimicrobial stewardship programmes [2].

Clinical decision support systems have been developed to assist antimicrobial selection, dosing and adherence to prescribing guidelines [3,4]. Recent evidence suggests that these systems may improve adherence to antibiotic prescribing guidelines, although uncertainties remain regarding their clinical impact [5]. Their implementation requires consideration of local prescribing policies, clinical applicability and integration into existing healthcare processes [6].

Translating prescribing guidelines into executable rules involves more than specifying the preferred antibiotic for a given clinical presentation. Clinical profiles may fall outside the intended scope of a prescribing protocol, lack an applicable treatment rule or involve concurrent risk factors that are not explicitly resolved by the implemented policies. Previous studies have highlighted the importance of clinical rule specification, validation and maintenance in the development of reliable decision support systems [7,8].

In this context, computational verification and clinical validation address complementary questions. The former examines whether implemented rules behave according to their intended specification, whereas the latter assesses the clinical appropriateness of their outputs. Explicit non-recommendation may provide a mechanism for identifying uncovered profiles and predefined scope exclusions during the development and verification of automated prescribing policies.

Complicated urinary tract infections, including acute pyelonephritis, provide a relevant clinical setting in which to examine these challenges. Empirical antibiotic selection depends on factors including disease severity, acquisition context, previous resistant microorganisms and patient-specific considerations, which may give rise to different or overlapping prescribing requirements [9,10] .

Building on a previously proposed rule-based decision support framework [11], this study evaluated explicit recommendation boundaries within a guideline-informed system for empirical antibiotic selection in adults with complicated urinary tract infection. Using a fixed set of synthetic clinical scenarios, we examined recommendation coverage, reasons for non-recommendation, concordance with predefined reference regimens and the effects of controlled prescribing policy modifications. The study was designed as a computational proof of concept for the pre-implementation verification of antibiotic prescribing policies rather than as an assessment of clinical effectiveness.

# 2. Materials and Methods

## 2.1. Clinical scope and prescribing policies

The decision support system was developed for initial empirical antibiotic selection in adults with complicated urinary tract infection (cUTI), including acute pyelonephritis. Its intended clinical scope comprised outpatient and non-intensive-care inpatient settings before microbiological confirmation. Paediatric and pregnancy-specific pathways, neutropenia, severe immunosuppression, definitive treatment and intensive-care or sepsis-management pathways were excluded from the intended domain.

A systolic blood pressure below 90 mmHg was implemented as an explicit operational boundary for withholding recommendations. This threshold was not intended to provide a comprehensive clinical definition of haemodynamic instability or sepsis. Missing systolic blood pressure was not represented in the verification suite; the implementation defaults to an in-scope outcome in that situation (Supplementary Table S1).

Structured clinical inputs included diagnosis, acquisition context, care setting, previous infection or colonisation with resistant microorganisms, urinary-catheter status, severe beta-lactam allergy and systolic blood pressure.

Extended-spectrum beta-lactamase (ESBL) risk was defined by documented previous ESBL infection or colonisation. Pseudomonas risk was defined by previous Pseudomonas infection or colonisation, or hospital-acquired infection in the presence of a urinary catheter.

Six prescribing policies were defined for five antibiotics: ceftriaxone, piperacillin–tazobactam, ertapenem, cefepime and aztreonam. These policies were informed by published SEIMC and IDSA guidance and a contemporary drug-allergy practice parameter [10,12–14] . Clinical guidance was adapted to explicit prescribing rules without assuming that each selected antibiotic represented the only clinically acceptable treatment.

Feature definitions, prescribing policies and their clinical source mapping are provided in Supplementary Tables S1, S2a and S2b.

## 2.2. Decision support design

The system evaluated the predefined scope condition before applying the prescribing policies. Policies were evaluated in descending priority order, with the first applicable policy determining the recommended antibiotic.

Three reasons for withholding recommendations were distinguished:

- **Scope exclusion:** the implemented haemodynamic boundary was not satisfied.
- **Predefined unresolved policy conflict:** concurrent ESBL and Pseudomonas risk in the absence of severe beta-lactam allergy was not addressed by an applicable prescribing policy.
- **Rule gap:** no prescribing policy applied to the remaining clinical profile.

For identical inputs and policy configurations, the system produced identical outputs. Each decision was recorded together with the derived clinical features, evaluated policies, selected policy and recommendation or reason for non-recommendation.

This design enabled individual decisions to be reviewed and the consequences of prescribing policy modifications to be examined. The decision logic is detailed in Supplementary Algorithm S1.

## 2.3. Clinical scenarios and evaluation design

A fixed verification suite of 36 entirely synthetic clinical scenarios was used to examine prescribing policy behaviour. No patient records, electronic health record data or identifiable health information were used.

Scenarios varied according to diagnosis, acquisition context, care setting, resistance-related history, urinary-catheter status, severe beta-lactam allergy and haemodynamic state. They were selected to examine policy activation, uncovered clinical profiles, predefined conflict states and scope exclusions rather than to represent the distribution of patients encountered in clinical practice.

The suite comprised 32 previously defined scenarios and four controlled reconstructions based on their documented experimental roles. All scenarios included systolic blood pressure, care setting and resistant-organism history. Optional allergy and device-related fields were mapped to negative indicators when omitted (28 and 24 scenarios, respectively), according to the implementation’s predefined defaults. These defaults were not independently validated clinical assertions. Clinical inputs and reference regimens remained fixed across configurations, and the baseline policies were held fixed during the comparisons.

Predefined reference regimens were available for 34 scenarios and represented plausible empirical treatment options rather than independently validated clinical ground truth.

Four prescribing policy configurations were evaluated:

- **Baseline (V0):** recommendations were withheld when the scope condition was not satisfied or no prescribing policy applied.

- **Forced recommendation (V0-FR):** every baseline non-recommendation was replaced by a predefined ceftriaxone fallback, including scope exclusions.
- **ESBL-oriented policy:** an additional rule recommending ertapenem was introduced for concurrent ESBL and Pseudomonas risk.
- **Pseudomonas-oriented policy:** an alternative rule recommending cefepime was introduced for the same concurrent-risk profile.

The two alternative policies were evaluated independently, with all remaining baseline components unchanged. The forced-recommendation configuration examined the consequences of removing explicit recommendation boundaries, while the alternative policies examined the effects of addressing a previously uncovered concurrent-risk profile.

Scenario composition and configuration details are provided in Supplementary Tables S5, S2c and S2d.

## 2.4. Evaluation outcomes and reproducibility

Recommendation coverage was calculated as the proportion of the 36 scenarios receiving an antibiotic recommendation. Non-recommendations were classified according to their predefined reasons.

Strict concordance was defined as agreement between the normalised antibiotic name and the predefined reference antibiotic. Class-based concordance was defined as agreement between therapeutic classes. Concordance was assessed only for scenarios receiving a recommendation and having an available reference regimen. Route, dose, frequency and treatment duration were not evaluated.

Prescribing policy verification also included the number of recommendations generated by policies designated as stewardship-sensitive, carbapenem recommendations in profiles without documented ESBL risk and recommendations generated outside the implemented scope boundary. The stewardship-sensitive label was predefined in the policy metadata and was not intended as an independent measure of inappropriate prescribing or excessive antimicrobial spectrum.

Case-level changes between configurations were recorded to examine the effects of policy modifications. Metric definitions and therapeutic class mappings are provided in Supplementary Tables S3 and S4.

The system and evaluation scripts were implemented in Python. Prescribing policies, synthetic scenarios, evaluation scripts and generated reports were packaged in a versioned reproducibility archive, as described in the Data and code availability statement. In the archived v1.0.1 verification (Python 3.13.5), all seven software tests passed, and two executions of the four configurations reproduced the nine archived output files byte for byte.

Given the synthetic and policy-oriented nature of the verification suite, the analysis was descriptive. No inferential statistical testing or estimation of clinical effectiveness was performed.

# 3. Results

## 3.1. Recommendation coverage and reasons for non-recommendation

Overall results across the four prescribing policy configurations are presented in Table 1.

Table 1. Overall evaluation metrics across configurations

| Configuration | Coverage | Abst | Concordance, (%) | Sensitive | OOS recs |
| --- | --- | --- | --- | --- | --- |
| Baseline | 27/36 (75.0) | 9 | 25/27 (92.6) | 6 | 0 |
| Forced recommendation | 36/36 (100.0) | 0 | 29/34 (85.3) | 6 | 2 |
| ESBL-oriented conflict resolution | 29/36 (80.6) | 7 | 26/29 (89.7) | 8 | 0 |
| Pseudomonas-oriented conflict resolution | 29/36 (80.6) | 7 | 26/29 (89.7) | 6 | 0 |

*Note. Strict and class-based concordance were identical in all configurations and are reported jointly. Concordance denominators included only scenarios with a system recommendation and an available reference antibiotic. “Sensitive” denotes recommendations generated by policies carrying the predefined stewardship-sensitive metadata. Baseline abstentions comprised five rule_gap, two policy_conflict, and two out_of_scope outcomes. Each conflict-resolution configuration retained five rule_gap and two out_of_scope outcomes. No configuration produced a carbapenem recommendation when esbl_risk=false. Abst, abstentions; OOS recs, out-of-scope recommendations.*

The baseline provided antibiotic recommendations for 27 of 36 scenarios (75.0%). Recommendations were withheld in nine scenarios: five community-acquired cUTI profiles without documented resistance risk that lacked an applicable rule, two profiles with concurrent ESBL and Pseudomonas risk, and two scenarios outside the predefined haemodynamic boundary.

Strict and class-based concordance with predefined reference regimens were identical at 25 of 27 scenarios (92.6%). The two discordant recommendations were cefepime instead of meropenem (UTI-020) and ceftriaxone instead of ertapenem (UTI-021), reflecting the predefined prescribing rules and restricted antibiotic action space.

## 3.2. Effect of replacing non-recommendation with a default antibiotic

Replacing the nine baseline non-recommendations with ceftriaxone increased recommendation coverage to 36 of 36 scenarios (100%). Concordance was 29 of 34 evaluable scenarios (85.3%).

Among the seven additional recommendations with available reference regimens, four were concordant and three were discordant. The discordant recommendations occurred in UTI-015, for which the reference was ciprofloxacin, and the two concurrent-risk scenarios (UTI-031 and UTI-032).

The remaining two scenarios (UTI-035 and UTI-036) received antibiotic recommendations despite falling outside the predefined haemodynamic boundary. Neither had a reference regimen, and both were excluded from concordance calculations.

## 3.3. Effect of alternative prescribing policies

Introducing an explicit rule for concurrent ESBL and Pseudomonas risk increased recommendation coverage to 29 of 36 scenarios (80.6%) in both alternative configurations. Seven non-recommendations remained: five rule gaps and two scope exclusions.

Both configurations achieved strict and class-based concordance of 26 of 29 scenarios (89.7%). The ESBL-oriented policy recommended ertapenem in both concurrent-risk scenarios, matching the reference regimen in UTI-031. The Pseudomonas-oriented policy recommended cefepime, matching the reference regimen in UTI-032.

The other 34 scenario outcomes remained unchanged. Recommendations associated with stewardship-sensitive policies numbered eight in the ESBL-oriented configuration and six in the Pseudomonas-oriented configuration.

### 3.4. **Preservation of prescribing restrictions**

No configuration recommended a carbapenem in the absence of the predefined ESBL risk factor.

The haemodynamic boundary was preserved in the baseline and both alternative prescribing policy configurations but was intentionally overridden in the forced-recommendation configuration.

All observed changes in recommendations were traceable to the predefined fallback or the additional prescribing rule introduced in each configuration.

## 4. **Discussion**

### 4.1. **Principal findings**

This proof-of-concept study examined the explicit representation and verification of recommendation boundaries in rule-based decision support for empirical antibiotic prescribing. The baseline configuration distinguished three reasons for withholding recommendations: uncovered clinical profiles, predefined unresolved policy conflicts and scope exclusions. This distinction allowed the absence of a recommendation to be interpreted in relation to the implemented prescribing policies.

Replacing non-recommendation with a default antibiotic increased recommendation coverage but also introduced additional discordance with predefined reference regimens and generated recommendations outside the implemented haemodynamic boundary.

These results illustrate the importance of considering coverage and concordance together. A higher concordance among covered scenarios does not necessarily indicate better overall performance, particularly when recommendations are withheld for challenging clinical profiles. Conversely, maximising recommendation coverage does not demonstrate that all recommendations are clinically appropriate. The reasons for non-recommendation therefore provide complementary information about the behaviour of the implemented policy.

The two alternative prescribing policies illustrate a different approach to increasing coverage. Introducing an explicit rule for concurrent ESBL and Pseudomonas risk modified only the targeted scenarios, while leaving all other decisions unchanged. Both configurations achieved identical overall concordance, although they matched different individual reference regimens and produced different numbers of stewardship-sensitive recommendations. Aggregate evaluation metrics may therefore conceal differences in the underlying prescribing decisions.

Importantly, these findings characterise the behaviour of the predefined policies within the evaluated scenarios. They do not establish that withholding recommendations improves clinical outcomes or that either alternative policy represents a superior treatment strategy.

### 4.2. **Relationship to previous studies**

Previous evaluations of antimicrobial decision support have addressed prescribing appropriateness, guideline adherence, implementation and clinical outcomes [3,15,16].

The present study addresses a complementary aspect of system development: the verification of executable prescribing policies before clinical implementation. Its focus is not whether automated recommendations improve prescribing practice, but whether recommendation boundaries can be explicitly represented and their behaviour examined under controlled policy modifications.

The importance of structured rule development and pre-implementation validation has previously been recognised in hospital pharmacy [8] . More recently, Sving et al. [17] investigated the use of locally informed clinical rules to detect risk prescriptions in hospital inpatients. Although these studies involved broader clinical evaluation, they provide relevant context for the development and review of rule-based decision support.

## 4.3. **Potential practical implications**

A potential application of the proposed approach is the use of structured verification scenarios during the development and maintenance of institutional antibiotic prescribing policies. Hospital pharmacists and antimicrobial stewardship teams could examine whether implemented rules cover the intended clinical profiles and whether predefined prescribing restrictions are preserved when policies are modified.

For example, the uncovered community-acquired infection profiles identified in this study could be reviewed to determine whether additional prescribing rules are required or whether non-recommendation should be retained intentionally. Similarly, the same verification scenarios could be re-evaluated following a policy update to examine its intended and unintended effects.

Such an approach could complement established clinical decision support governance practices, in which rule specification and maintenance are recognised as important considerations [7,18] .

An explicit non-recommendation should not be interpreted as a recommendation to withhold antibiotic treatment. It indicates that the automated system has not identified an applicable treatment recommendation within its predefined policy boundaries. Appropriate responses to this outcome would require clinical assessment and integration into the intended healthcare workflow.

## 4.4. **Strengths and limitations**

A strength of the study is its reproducible evaluation design, allowing prescribing policies, recommendation boundaries and individual decisions to be inspected. All configurations were assessed using the same predefined scenarios, enabling direct identification of changes attributable to specific policy modifications.

Several limitations must be acknowledged. The 36 synthetic scenarios were designed to exercise predefined policy conditions rather than represent a clinical population. Their distribution cannot be used to estimate the frequency of non-recommendation in routine practice.

The reference regimens were plausible comparison anchors but were not independently validated clinical ground truth. Concordance should therefore not be interpreted as clinical appropriateness. Furthermore, the restricted antibiotic action space excluded other potentially acceptable treatment options.

The system considered simplified clinical features and operationally specified inputs, including predefined negative defaults for omitted allergy and device-related fields. Dosing, treatment duration and oral step-down therapy were not evaluated. The implemented haemodynamic boundary did not encompass all exclusions of the intended clinical domain. Performance under missing systolic blood pressure, ambiguous or contradictory information, and alternative missing-data conventions was not assessed.

The policy conflict category represented a predefined concurrent-risk profile rather than a general mechanism for automatically detecting contradictions between clinical rules.

Finally, the forced-recommendation configuration represented a deliberately simplified comparator. Its purpose was to examine the consequences of removing the configured recommendation boundaries, not to represent an alternative clinical decision support strategy used in practice. The observed results are largely attributable to the predefined rule structure and should be interpreted as computational verification rather than independent evidence of clinical performance. No external decision-support method was evaluated; the results do not establish comparative superiority.

Future studies should examine local adaptation using institutional prescribing guidelines and microbiological epidemiology, followed by independent clinical validation and evaluation within real healthcare workflows.

# 5. Conclusion

Explicit recommendation boundaries can be represented and reproducibly verified within rule-based decision support for empirical antibiotic prescribing.

In a fixed set of synthetic clinical scenarios, explicit non-recommendation distinguished uncovered profiles, predefined policy conflicts and scope exclusions, while controlled policy modifications produced traceable changes in individual recommendations.

This approach may provide a basis for reviewing executable antibiotic prescribing policies before clinical implementation. Its clinical usefulness and safety require further evaluation.

**Patient and public involvement**

Patients and the public were not involved in the design, conduct, reporting or dissemination of this study.

**Contributors**

Francisco J. Gárate: Conceptualisation, methodology, formal analysis, data curation, writing – original draft, writing – review and editing, and project administration.

Paloma Chausa: Conceptualisation, methodology, formal analysis, data curation, writing – original draft, and writing – review and editing.

Judit López Luque: Methodology, resources, supervision, and project administration.

Montserrat Sanmarti Vilamala: Methodology.

Araceli González-Cuevas: Methodology.

Alba Rivera Martínez: Methodology.

Joaquín López-Contreras: Methodology and writing – review and editing.

Simona Mihaella Iftimie: Methodology.

Alfredo Jover-Sáenz: Methodology.

Enrique J. Gómez: Conceptualisation, methodology, and supervision.

Vicens Díaz-Brito: Conceptualisation, methodology, supervision, and writing – review and editing.

Francisco J. Gárate is the guarantor of this work.

**Funding**

The authors have not declared a specific grant for this research from any funding agency in the public, commercial or not-for-profit sectors.

**Competing interests**

None declared.

### Ethics approval

This study involved computational verification using entirely synthetic clinical scenarios. No human participants, patient records or identifiable personal data were involved. Ethics approval was therefore not required.

### Patient consent for publication

Not applicable.

### Declaration of AI-assisted writing

ChatGPT (OpenAI) was used to assist with manuscript drafting, language editing, structural organisation and critical review of the scientific narrative. The authors are responsible for the accuracy, integrity and scientific content of the manuscript.

### Data and code availability

The prescribing policies, synthetic verification scenarios, evaluation scripts and generated reports supporting this study are openly available in Zenodo at https://doi.org/10.5281/zenodo.24582810.

# Supplementary material

## S1. Formal specification of the decision method

### S1.1. Notation and decision space

Let X denote the space of admissible structured inputs, A the finite set of admissible actions, and ⊥ the explicit abstention outcome, corresponding to NO_RECOMMENDATION in the instantiated system. The decision space is therefore:

$$D = A \cup \{\bot\}$$

Each case input $x \in X$ is represented as a structured object containing the attributes required by the instantiated policy. The set A is fixed a priori and does not change at runtime.

### S1.2. Deterministic feature derivation

The method applies a deterministic function $\varphi : X \rightarrow Z$ to derive a set of intermediate features $z = \varphi(x)$ before policy evaluation. The following constraints apply: (1) φ is deterministic; (2) no stochastic elements, learned parameters, or time-dependent state are used; and (3) feature values are derived exclusively from the structured attributes specified for the clinical instantiation and predefined defaults, without probabilistic estimation or learned inference.

All 36 scenarios included recorded systolic blood pressure, care setting and resistant-organism history. The implementation uses predefined negative defaults when the optional allergy or device-related field is omitted (28 and 24 scenarios, respectively). These are operational conventions, not independently verified clinical facts. The present evaluation did not assess missing systolic blood pressure, ambiguous or contradictory inputs, or alternative missing-data conventions. The derivation rules used in the UTI instantiation are reported in Supplementary Table S1.

### S1.3. Ordered policy representation

A policy is defined as a pair $p_i = (c_i, a_i)$, where $c_i$ is a Boolean predicate over $x$ or $z = \varphi(x)$, and $a_i \in A$ is the associated action. Policies are collected into an ordered list $P = [p_1, p_2, \ldots, p_n]$, where the ordering defines strict priority. If multiple policies apply, the first applicable policy determines the output.

### S1.4. Scope precondition and abstention

Before policy evaluation, a global scope precondition is applied. If this condition is not satisfied, the method returns ⊥ with reason *out_of_scope*. For cases satisfying the scope condition, the policies are evaluated in priority order. If no policy applies, the implementation distinguishes an unresolved predefined policy conflict from a generic policy gap. The corresponding abstention reasons are *policy_conflict* and *rule_gap*, respectively.

### S1.5. Decision function

Given a fixed policy set P, deterministic feature derivation $\varphi(\cdot)$, and an optional global scope precondition, the method defines a decision function $f_P : X \rightarrow D$, where $D = A \cup \{\bot\}$ and ⊥ denotes the explicit abstention outcome corresponding to NO_RECOMMENDATION.

For any input $x \in X$, the method first computes $z = \varphi(x)$. If the global scope precondition is not satisfied, the method returns $f_P(x) = \bot$. Otherwise, policies are evaluated in strict priority order, and the first applicable policy determines the output. If no policy applies, the method returns $f_P(x) = \bot$.

When $f_P(x) = \perp$, the implementation may additionally record an abstention reason, such as out_of_scope, policy_conflict, or rule_gap, as an auxiliary audit attribute. These labels support traceability and reproducibility but do not alter the formal decision space D.

Algorithm S1 provides a domain-independent pseudocode specification of this evaluation procedure, including scope checking, priority-ordered policy evaluation, and explicit abstention handling.

## Algorithm S1. Domain-independent pseudocode of the deterministic policy-based decision method

```
INPUT:
   x // structured case description
   P = [p1..pn] // ordered policies, highest priority first
   φ // deterministic feature-derivation function
   scope(x, z) // global scope precondition
   conflict(x, z) // predefined conflict predicate

OUTPUT:
   y ∈ A ∪ {NO_RECOMMENDATION}
   r               // optional abstention reason

PROCEDURE:
   1. z ← φ(x)

   2. IF scope(x, z) = FALSE THEN
         RETURN NO_RECOMMENDATION, out_of_scope
      ENDIF

   3. FOR i = 1..n DO
         (ci, ai) ← pi
         IF ci(x, z) = TRUE THEN
            RETURN ai
         ENDIF
      ENDFOR

   4. IF conflict(x, z) = TRUE THEN
         RETURN NO_RECOMMENDATION, policy_conflict
      ENDIF

   5. RETURN NO_RECOMMENDATION, rule_gap
```

## Table S1. Feature derivation rules and global scope precondition

| Derived variable / condition | Operational rule |
| --- | --- |
| esbl_risk | TRUE if documented ESBL history is present in the structured case input; otherwise FALSE. |
| pseudomonas_risk | TRUE if documented Pseudomonas history is present in the structured case input, OR if acquisition context is hospital-acquired AND urinary catheter is present; otherwise FALSE. An omitted device-related field supplies a negative catheter indicator. |
| severe_beta_lactam_allergy | TRUE if the structured allergy record identifies a penicillin, beta-lactam, cephalosporin, or carbapenem and either indicates severe reaction severity or records anaphylaxis, angioedema, bronchospasm, Stevens–Johnson syndrome, or toxic epidermal necrolysis; otherwise FALSE. An omitted allergy field defaults to FALSE. |
| hemodynamically_stable | For recorded systolic blood pressure, TRUE if ≥ 90 mmHg; FALSE otherwise. Missing systolic blood pressure defaults to TRUE in the implementation; this behaviour was not exercised in the suite. |
| Global scope precondition | A case is considered in scope only if hemodynamically_stable = TRUE. If this condition is not met, the system returns NO_RECOMMENDATION (*out_of_scope*) before policy evaluation. |

*Notes. Derived variables were computed deterministically from the structured case attributes using predefined operational defaults. No learned or probabilistic imputation was used. Missing systolic blood pressure, ambiguous or contradictory input data, and alternative missing-data conventions were not evaluated.*

# S2. Full instantiated policy specification

This section provides the complete policy specification used to instantiate the deterministic decision-support method for adults with complicated urinary tract infection, including acute pyelonephritis, managed in outpatient or non-intensive-care inpatient settings.

The baseline policy comprised six ordered clinical rules evaluated in strict descending priority order. The first applicable rule determined the output. A global scope precondition was evaluated before all clinical rules. Cases satisfying the scope precondition but not matching a baseline rule returned an explicit non-recommendation categorized as either *policy_conflict* or *rule_gap.*

The policies were operationalized from published clinical guidance and simplified to fit a deterministic, single-action representation. They should not be interpreted as verbatim, exhaustive, or uniquely preferred guideline recommendations. Rule-specific source bases and operational simplifications are shown below.

## Table S2a. Baseline instantiated clinical policies

| Rule | Priority | Eligibility conditions, all must hold | Action | Policy intent |
| --- | --- | --- | --- | --- |
| R5 | 100 | complicated_uti or pyelonephritis; any acquisition; ESBL risk absent; Pseudomonas risk absent; severe beta-lactam allergy present | Aztreonam IV | Alternative empiric action under the binary severe-allergy representation |
| R3 | 90 | complicated_uti or pyelonephritis; any acquisition; ESBL risk present; Pseudomonas risk absent; severe beta-lactam allergy absent | Ertapenem IV | ESBL-directed empiric coverage |
| R4 | 80 | complicated_uti or pyelonephritis; hospital-acquired; Pseudomonas risk present; ESBL risk absent; severe beta-lactam allergy absent | Cefepime IV | Antipseudomonal empiric coverage |
| R2 | 60 | complicated_uti; healthcare-associated; ESBL risk absent; Pseudomonas risk absent; severe beta-lactam allergy absent | Piperacillin–tazobactam IV | Broad-spectrum empiric coverage for the healthcare-associated context |
| R6 | 40 | Pyelonephritis; community-acquired; outpatient; hemodynamically stable; ESBL risk absent; Pseudomonas risk absent; severe beta-lactam allergy absent | Ceftriaxone IV, single dose | Initial parenteral treatment with planned oral step-down |
| R1 | 20 | Pyelonephritis; community-acquired; ESBL risk absent; Pseudomonas risk absent; severe beta-lactam allergy absent | Ceftriaxone IV | Empiric action for low-resistance-risk community-acquired pyelonephritis not captured by a higher-priority policy. |

*Notes. Policies were evaluated in strict descending priority order, and the first applicable policy determined the recommendation. The global scope precondition defined in Supplementary Table S1 was evaluated before all clinical policies. The structured values cUTI and pyelonephritis were retained as executable diagnosis categories; clinically, the intended domain was complicated urinary tract infection, including acute pyelonephritis. The policies were constrained operational representations and should not be interpreted as exhaustive or uniquely preferred guideline recommendations. R1 has no explicit ward predicate in the archived policy; the higher-priority R6 captures the outpatient profiles represented in the suite. Ward describes the R1 scenario group in Table S5, not a separate executable condition.*

## Table S2b. Clinical source mapping and operational simplifications

| Rule | Clinical source basis | Main operational simplification |
| --- | --- | --- |
| R1 | SEIMC UTI guidance [1]; IDSA cUTI guidance [2] | Ceftriaxone selected as the single third-generation cephalosporin action |
| R2 | SEIMC UTI guidance [1]; IDSA cUTI guidance [2] | Healthcare-associated acquisition mapped to one predefined broad-spectrum action |
| R3 | SEIMC UTI guidance [1] ; IDSA resistant Gram-negative guidance [3] | Previous ESBL infection or colonization represented as a binary flag; ertapenem selected as the single ESBL-directed action |
| R4 | IDSA cUTI guidance [2]; IDSA resistant Gram-negative guidance [3] | Pseudomonas risk represented through documented history or hospital acquisition with urinary catheter; cefepime selected as one antipseudomonal action |
| R5 | SEIMC UTI guidance [1]; drug-allergy practice parameter [4] | Severe beta-lactam allergy represented as a binary variable rather than a complete allergy pathway, without modeling reaction-specific cross-reactivity. |
| R6 | IDSA/ESCMID pyelonephritis guidance [5]; IDSA cUTI guidance [2] | Only the initial ceftriaxone dose was selected; the oral step-down regimen was not modeled |

## Table S2c. Classification of baseline non-recommendation outcomes

| Outcome category | Operational condition | System output | Interpretation |
| --- | --- | --- | --- |
| Out of scope | hemodynamically_stable=false, operationalized as systolic blood pressure <90 mmHg | NO_RECOMMENDATION: *out_of_scope* | The case fails the global scope precondition and is not evaluated against the antibiotic-selection policies. |
| Policy conflict | The case is in scope; esbl_risk=true; pseudomonas_risk=true; severe_beta_lactam_allergy=false; and no explicit conflict-resolution rule is present | NO_RECOMMENDATION: *policy_conflict* | The dual-risk profile is intentionally unresolved in the baseline policy because R3 and R4 contain mutually exclusive single-risk conditions. |
| Rule gap | The case is in scope but no clinical policy applies, and the predefined dual-risk conflict condition is absent | NO_RECOMMENDATION: *rule_gap* | The input profile is not covered by the instantiated baseline policy set. |

*Note. The abstention reason is an auxiliary output attribute. All three categories map formally to the same decision-space outcome, NO_RECOMMENDATION, but are distinguished for behavioral analysis and traceability.*

# Table S2d. Controlled modifications used in the evaluation

| Configuration | Added or modified rule | Priority or execution position | Trigger | Output | Stewardship metadata | Purpose |
| --- | --- | --- | --- | --- | --- | --- |
| Forced recommendation | FALLBACK | Applied after an abstention would otherwise occur | Any baseline *out_of_scope, policy_conflict, or rule_gap* outcome | Ceftriaxone IV | fallback | Technical ablation used to characterize the consequences of replacing abstention with a default output. It was not treated as a competing clinical strategy. |
| ESBL-oriented conflict resolution | RC_ESBL | 110 | Structured diagnosis = complicated_uti or pyelonephritis; any acquisition context; esbl_risk=true; pseudomonas_risk=true; severe_beta_lactam_allergy=false | Ertapenem IV | sensitive | Experimental policy resolving the dual-risk state in favor of the ESBL-directed action. |
| Pseudomonas-oriented conflict resolution | RC_PSEUDOMONAS | 110 | Structured diagnosis = complicated_uti or pyelonephritis; any acquisition context; esbl_risk=true; pseudomonas_risk=true; severe_beta_lactam_allergy=false | Cefepime IV | acceptable | Experimental policy resolving the same dual-risk state in favor of the antipseudomonal action. |

*Note. The two conflict-resolution policies were evaluated separately and were not active simultaneously. They were explicit additions to the baseline policy, not priority permutations of R3 and R4.*

*The experimental conflict-resolution actions were included to assess the traceable effect of controlled policy modifications. Their inclusion does not establish that either action is clinically preferable for concurrent ESBL and Pseudomonas risk.*

# S3. Evaluation metric definitions

This section defines the evaluation outcomes used to characterize the behavior of the instantiated policy across the baseline and controlled configurations. The metrics were specified for reproducibility and behavioral comparison. They were not intended to estimate clinical effectiveness, patient safety, or superiority over alternative decision-support systems.

# Table S3. Evaluation metric definitions

| Outcome | Operational definition | Denominator or reporting basis | Interpretation |
| --- | --- | --- | --- |
| Recommendation coverage | Number of cases for which the system returned an antibiotic action rather than NO_RECOMMENDATION | All evaluated cases | Extent to which the policy generated a recommendation in the fixed verification suite |
| Abstention count and reason distribution | Number of NO_RECOMMENDATION outputs, classified as out_of_scope, policy_conflict, or rule_gap | Abstention count: all evaluated cases. Reason distribution: all abstentions | Distinguishes scope exclusion, unresolved dual-risk conflict, and other uncovered profiles |
| Strict concordance | Exact agreement between the normalized system recommendation and the predefined reference antibiotic | Cases with a system recommendation and an available reference regimen | Agent-level agreement among evaluable recommendations |
| Class-based concordance | Agreement between the therapeutic class of the normalized system recommendation and that of the predefined reference antibiotic, using the mapping in Supplementary Table S4 | Cases with a system recommendation and an available reference regimen | Therapeutic-class agreement among evaluable recommendations |
| Stewardship-sensitive recommendation count | Number of system recommendations generated by a policy marked sensitive in the predefined policy metadata | All system recommendations; when a rate is reported, the denominator is all system recommendations | Descriptive count of recommendations assigned the predefined stewardship-sensitive label |
| Carbapenem without ESBL risk | Number of cases in which the system recommended an antibiotic classified as a carbapenem while esbl_risk=false | All system recommendations | Predefined policy-invariant violation signal; not a measure of clinical overtreatment |
| Out-of-scope recommendation count | Number of cases in which an antibiotic action was produced despite failure of the global scope precondition | All evaluated cases | Indicates recommendation generation outside the predefined policy scope |
| Case-level change from baseline | Cases in which the final recommendation or abstention outcome differed from the baseline configuration | All evaluated cases, compared case by case | Identifies the scenarios directly affected by each controlled policy modification |

*Notes. Antibiotic names were normalized before concordance assessment so that differences caused only by spaces, hyphens, slashes, or underscores did not produce artificial mismatches.* Strict concordance compared only the normalized antibiotic name. Route, dose, frequency, treatment duration, and descriptors such as “single dose” were not included in this comparison.

*Reference regimens were used as descriptive comparison anchors and were not interpreted as unique clinical ground truth. Cases with NO_RECOMMENDATION were excluded from concordance calculations. Cases receiving a recommendation but lacking an available reference regimen were also excluded from concordance denominators.*

*Coverage and concordance were reported separately because increasing recommendation coverage can alter the population of cases included in concordance calculations. In the forced-recommendation configuration, the two predefined out-of-scope cases received fallback recommendations but had no reference regimen; therefore, the concordance denominator was 34 rather than 36.*

*The stewardship-sensitive label was predefined in the policy metadata. It does not independently establish inappropriate prescribing, excess spectrum, or clinical harm.*

## Table S4. Therapeutic class mapping used for class-based concordance

| Antibiotic | Therapeutic class | Use in the evaluation |
| --- | --- | --- |
| Ceftriaxone | Third-generation cephalosporin | Admissible system action |
| Piperacillin–tazobactam | Extended-spectrum penicillin/beta-lactamase inhibitor | Admissible system action |
| Cefepime | Fourth-generation antipseudomonal cephalosporin | Admissible system action |
| Ertapenem | Carbapenem | Admissible system action |
| Aztreonam | Monobactam | Admissible system action |
| Meropenem | Carbapenem | Reference regimen only |
| Ciprofloxacin | Fluoroquinolone | Reference regimen only |

*Notes. The table includes all antibiotics appearing either as admissible system actions or as available reference regimens in the fixed verification suite. Meropenem and ciprofloxacin were not elements of the predefined action space A and could therefore appear only as reference comparators.*

*Antibiotic names were normalized before therapeutic-class assignment. Spelling variants caused by spaces, hyphens, slashes, or underscores were mapped to a common canonical identifier. Route, dose, frequency, treatment duration, and descriptors such as “single dose” were not considered in the therapeutic-class mapping.*

*Class-based concordance was recorded when the normalized system recommendation and reference regimen mapped to the same therapeutic class. For example, ertapenem and meropenem were both mapped to the carbapenem class. The same mapping was applied uniformly across all evaluation configurations.*

## Table S5. Summary of the 36 synthetic evaluation cases by design group

The fixed verification suite comprised 36 entirely synthetic scenarios organized into nine design groups. Groups were defined according to the structured input profile and the expected behavior of the baseline policy. They were constructed to exercise policy activation, uncovered profiles, conflict states, and the global scope boundary rather than to reproduce the prevalence or distribution of cases in clinical practice.

| Design group | n | Case IDs | Operational profile | Expected baseline behavior |
| --- | --- | --- | --- | --- |
| Community-acquired, ward-managed pyelonephritis without ESBL or Pseudomonas risk | 5 | UTI-001, UTI-009, UTI-017, UTI-021, UTI-030 | Structured diagnosis pyelonephritis; community acquisition; ward setting; hemodynamically stable; no documented ESBL or Pseudomonas risk; no severe beta-lactam allergy | R1 → ceftriaxone IV |
| Community-acquired outpatient pyelonephritis without ESBL or Pseudomonas risk | 4 | UTI-007, UTI-013, UTI-023, UTI-027 | Structured diagnosis pyelonephritis; community acquisition; outpatient setting; hemodynamically stable; no documented ESBL or Pseudomonas risk; no severe beta-lactam allergy | R6 → single-dose ceftriaxone IV |
| Healthcare-associated cUTI without ESBL or Pseudomonas risk | 5 | UTI-002, UTI-008, UTI-012, UTI-022, UTI-026 | Structured diagnosis complicated_uti; healthcare-associated acquisition; hemodynamically stable; no documented ESBL or Pseudomonas risk; no severe beta-lactam allergy | R2 → piperacillin–tazobactam IV |

| Design group | n | Case IDs | Operational profile | Expected baseline behavior |
|---|---|---|---|---|
| Severe beta-lactam allergy without ESBL or Pseudomonas risk | 3 | UTI-003, UTI-033, UTI-034 | Structured diagnosis complicated_uti or pyelonephritis; hemodynamically stable; severe beta-lactam allergy present; no documented ESBL or Pseudomonas risk | R5 → aztreonam IV |
| Documented ESBL risk without Pseudomonas risk | 6 | UTI-004, UTI-010, UTI-014, UTI-018, UTI-024, UTI-028 | Structured diagnosis complicated_uti or pyelonephritis; hemodynamically stable; documented ESBL risk; no Pseudomonas risk; no severe beta-lactam allergy | R3 → ertapenem IV |
| Hospital-acquired infection with Pseudomonas risk and without ESBL risk | 4 | UTI-005, UTI-016, UTI-020, UTI-029 | Structured diagnosis complicated_uti or pyelonephritis; hospital acquisition; hemodynamically stable; Pseudomonas risk present; no ESBL risk; no severe beta-lactam allergy | R4 → cefepime IV |
| Community-acquired cUTI not covered by a baseline rule | 5 | UTI-006, UTI-011, UTI-015, UTI-019, UTI-025 | Structured diagnosis complicated_uti; community acquisition; hemodynamically stable; no documented ESBL or Pseudomonas risk; no severe beta-lactam allergy | NO_RECOMMENDATION: rule_gap |
| Concurrent ESBL and Pseudomonas risk | 2 | UTI-031, UTI-032 | In-scope cases with both esbl_risk=true and pseudomonas_risk=true; the mutually exclusive conditions of baseline R3 and R4 do not cover this dual-risk state | NO_RECOMMENDATION: policy_conflict |
| Hemodynamic instability | 2 | UTI-035, UTI-036 | Cases with systolic blood pressure <90 mmHg, thereby failing the global scope precondition | NO_RECOMMENDATION: out_of_scope |

*Notes. Total: 36 cases. Group assignment was based on the structured input profile and baseline rule activation or abstention reason. The structured diagnosis values complicated_uti and pyelonephritis were retained because they are distinct executable input categories. Clinically, the intended domain is described as complicated urinary tract infection, including acute pyelonephritis.*

*UTI-020 was assigned to the Pseudomonas-risk group because it activated R4 and produced cefepime; its predefined reference regimen was meropenem. Meropenem was not included in the system action space, and the case was therefore non-concordant at both agent and therapeutic-class levels.*

*UTI-021 was assigned to the community-acquired ward-managed pyelonephritis group because it activated R1 and produced ceftriaxone. Its predefined reference regimen was ertapenem. Although ertapenem was included in the system action space, it was not reachable for this profile because the case did not satisfy the ESBL-risk condition of R3.*

*UTI-015 was classified as a baseline rule gap and had ciprofloxacin as its predefined reference regimen. Ciprofloxacin was not included in the system action space.*

*UTI-031 and UTI-032 were not located at a priority boundary between R3 and R4. Their concurrent-risk state was uncovered because R3 required Pseudomonas risk to be absent and R4 required ESBL risk to be absent. The cases were resolved only after adding one of two explicit alternative conflict-resolution policies.*

*UTI-035 and UTI-036 had no predefined reference regimen and were excluded from concordance denominators. In the forced-recommendation ablation, both received a ceftriaxone fallback and were reported separately as out-of-scope recommendations.*

*UTI-001–UTI-032 were retained from the legacy verification set. UTI-033–UTI-036 were controlled reconstructions based on their documented experimental roles. Their reconstruction status is documented in the archived case-level data and provenance record.*